# How Quiet is an Ant Pissing on Cotton?

# Metaphor, Creativity and Semantic Emergence in J-Space

Prof. Yair Neuman

Department of the Arts, Ben-Gurion University of the Negev, Israel, 84105

*Corresponding author: yneuman@bgu.ac.il; https://orcid.org/0000-0002-3920-0355

**Abstract**

The idea of metaphor as mapping has been challenged by emergentist theories, proposing that metaphors creatively generate meaning rather than map pre-established attributes from a source domain. This paper introduces J-space—a recently identified latent "workspace" in large language models—as a novel platform for studying this emergence. Limited to an in-depth analysis of a few literary metaphors, I analyze the concepts activated by a metaphor's source and target domains, alone and in combination, against those activated by the complete metaphor. The analysis provides an illustrative proof of concept for the benefits of using J-space for studying emergent properties of literary metaphors. The paper’s contributions are in suggesting that interpretability tools developed to understand LLMs' internal computation can be used for metaphor analysis, in illustrating the use of such a tool, and in proposing a new measure, "metaphorical residue," to quantify the degree of metaphorical semantic emergence. The paper is explicit about its exploratory status and limited scope.

*Keywords*: Metaphor creativity; Literary metaphor; Large language models; Interpretability; J-Space; Global workspace; case studies

# How Quiet is an Ant Pissing on Cotton?

# Metaphor, Creativity and Semantic Emergence in J-Space

“I’m going to be as quiet as an ant pissing on cotton” (Heist, directed by David Mamet, *2001, 22:53).*

## Introduction

Metaphor is a “form of figurative language in which one thing or idea is expressed in terms of another” (Ritchie, 2013). A weaker definition (Shanon, 1992, p. 661) suggests that it is an expression involving the figurative non-literal use of language. Integrated with Ritchie’s definition and ideas from cognitive linguistics, we may approach metaphor as:

A cognitive-linguistic mechanism that uses figurative non-literal language in which a rhetorical effect emerges through the association of two different domains.

Given the general idea of expressing one thing in terms of another, it is clear why metaphor has been discussed in terms of *mapping* from a source into a target domain. In this context, there is a clear salience of conceptual metaphor theory. The theory suggests that a metaphor is a *cognitive* mechanism used to understand an abstract concept (the "target domain") by asymmetrically mapping from a more embodied or concrete concept (the "source domain"). This mechanism and its embodied aspects have been extensively discussed by Lakoff and Johnson (1999; 2008) and inspired computational metaphor analysis (e.g., Neuman et al., 2017).

Shanon (1992) criticizes the idea that a metaphor “is a relationship between two given entities whose attributes are defined prior to the relationship established” (Shanon, 1992, p. 659). He argues that the generative, poetic core of metaphor cannot be reduced to mapping. In contrast, the metaphor does not draw on an already-differentiated conceptual system but operates on a more basic cognitive capacity for holistic, non-differentiated association, which is evidenced, he argues, in synesthesia, early child cognition, and literary language. In the context of literary metaphors, for instance, the author creatively generates the metaphor in the act of writing and the metaphor’s effect is the holistic emergent property of the author’s creativity. This perspective clearly aligns with current ideas suggesting that artworks do not *encode* meaning but *evoke* a form of mental experiencing (Author, in press-a). For example, Edward Hopper’s famous painting *Nighthawks* does not encode meaning (e.g., urban alienation). The painting evokes a whole field of experience through a variety of contextual cues. As we already learned from T. S. Eliot (Eliot, 1921), only poor art directly communicates with its audience. It means that only poor art explicitly encodes, while good art implicitly evokes by using subtle cues; Eliot named these cues *objective correlative,* defined by Author (in press-a) as a structured set of contextual cues that reliably evokes a corresponding mental state. In this sense, we can think of the role of a literary metaphor as evocative, and this function is executed not through simple mapping from a domain to a co-domain, but possibly through a complex emerging pattern such as those characterizing Deep Neural Networks.

Shanon’s idea can be illustrated as follows. In *Heist*, the hero Joe Moore, played by Gene Hackman, says: “I’m going to be as quiet as an ant pissing on cotton”. When we analyze this utterance, we first doubt whether it is a simile or a metaphor. This doubt is justified given the differences between these figures of speech (De Mendoza Ibáñez, 2023) as well as the complexities of the simile-metaphor differentiation (Reda, 2024). To decide, we should differentiate between a linguistic form and a cognitive function. While traditional rhetoric would classify the utterance as a simile on the grounds of its explicit comparative marker ("as”), from a cognitive perspective it is a metaphor. This argument rests on the idea that metaphor is not just a figure of speech but a mode of thought. From this perspective, the utterance can be understood as a metaphor because it asks the hearer to understand extreme *quietness* through a concrete imagined scenario of an ant pissing on cotton. It is important to clarify that I do not argue that similes and metaphors are the same, nor that the distinction between them is unimportant. The present paper is concerned with metaphorical constructs rather than rhetorical classification, and in this context, I interpret the above utterance as a metaphor, a move further justified in the following sections.

While a simile involves an explicit and simple comparison (e.g., he is brave as a lion), a metaphor implicitly evokes an experiential field through the activation of complex networks (Danesi, 2003). The above utterance is a metaphor because it produces its rhetorical effect by bringing together two conceptually unrelated domains: human behaviour and the imagined scenario of an ant urinating on cotton. First, we observe the use of figurative, non-literal use of language: Joe does not literally compare his volume of speech to the one produced by a pissing ant. The utterance constructs an imaginative scenario to *evoke*, *rather than simply communicate*, the notion of *extreme quietness*. Second, the utterance involves two different domains that are not conventionally associated: the speaker's degree of quietness and an ant's urinating scenario. The utterance, therefore, is clearly not a conventional metaphor but a literary metaphor, and here we approach the third point, which is that the utterance creatively associates these domains. The imagined interaction between the tiny ant and the soft, sound-absorbing cotton evokes an almost imperceptible sound. This property is projected onto the speaker's behaviour. The emerging rhetorical effect colors the literal meaning of the utterance with surprising, vivid, and even humorous connotations. In this case, the rhetorical form is a simile; the semantic mechanism is an imaginative figurative comparison (metaphorical in the broader sense); and the evoked experience creatively involves the expression of extreme quietness.

## Metaphors, Creativity and Blending

The idea that a metaphor's meaning can exceed what is separately available in its component domains is not new to this paper. It is the central claim of conceptual blending theory (Fauconnier & Turner, 1998; 1999; 2003). Shanon's (1992) generation-versus-selection distinction and blending theory's notion of *emergent structure* are, in this respect, closely related proposals, and the present paper can be read as broadly consistent with both. These approaches to metaphor are *emergentist* in the sense that the rhetorical effect is different from the semantic sum of its parts. What the current paper adds is, therefore, not a new theoretical argument but something that both Shanon and blending theory have generally lacked: *a computational platform for studying the emergence of meaning in literary metaphors*. Large Language Models (LLMs), Multimodal Large Language Models (mLLMs), and Generative AI provide new ways to discuss and reflect on creativity (e.g., Author, in press-b) and metaphors. In this context, we may approach the creativity of literary metaphors as the conceptual space that surprisingly emerges from the activation evoked by the utterance. This point will be clarified in the next sections.

## Computational Metaphor Analysis

The computational processing of metaphors (e.g., Ge, Mao & Cambria, 2023; Mao et al., 2023; Xiaoyu et al., 2024) has traditionally focused on metaphor identification/detection (e.g., Banou et al., 2025; Gandy et al., 2013; Neuman et al., 2013; Turney et al., 2011). The breakthroughs in LLMs, mLLMs, and Gen AI open new possibilities for analyzing metaphors (e.g., DiStefano, Patterson & Beaty, 2025; Lugli & Strapparava, 2025; van Heerden & Bas, 2024). Indeed, LLMs, such as GPT, have been used to identify and interpret metaphors (e.g., Fuoli, Huang, Littlemore, Turner & Wilding, 2026; Ichien, Stamenković, & Holyoak, 2024; Puraivan, Renau & Riquelme, 2024). For instance, Ichien, Stamenković, and Holyoak (2024) tested GPT-4 in interpreting metaphors from the Fig-QA dataset. For one type of metaphor tested, the “interpretations generated by GPT-4 were rated as superior to those provided by a group of college students” (ibid., p. 296). These findings, though, are met with criticism, and as argued by Sanchez-Bayona and Agerri (2025, p. 17642), “any alleged emergent abilities of LLMs to understand metaphorical language are the result of a combination of surface-level features, in-context learning, and linguistic knowledge.” This criticism, though, should be taken with a grain of salt, as the same processes may underlie human understanding of metaphors.

Given the inevitable limitations of learning about human processing from LLMs, we can still try to understand the latent conceptual structure evoked by LLMs when processing a metaphor. As LLMs are built on human-generated texts, they cannot be trivially used as a model of human cognition, but rather as a model of patterns emerging from human-generated texts. However, as those patterns are the outcomes of human activity, they teach us something about human cognition at *the aggregate level of texts*.

In this context, one of the potentially promising directions is the recent finding (Gurnee et al., 2026) that an LLM “developed a small collection of internal neural patterns”, the *J-space,* that function as a mental “workspace” analogous to the “global neuronal workspace” proposed by Dehaene and Naccache (2001) and Mashour et al.

(2022), suggesting that, at “any given time, many modular cerebral networks are active in parallel and process information in an *unconscious* manner” (my emphasis). Here, the Global Workspace Theory (GWT) describes the human brain as a collection of specialized, unconscious sub-systems (e.g., vision) that pass information to a single, centralized, shared space. A similar workspace seems to spontaneously emerge in LLMs, and Gurnee et al. (2026) suggest that it emerges as a “useful way to organize computation” and appears to be “a general solution that intelligent systems arrive at.”

It is at this point that the recent findings of Gurnee et al. (2026) become of particular interest because the J-space may be an interesting platform to study the creative aspect of metaphors. If Shanon is right that a metaphor such as the ant-and-cotton example does not map pre-established attributes but involves the online and creative generation of a relation between domains that have no prior conceptual connection, then the J-space offers, for the first time, a candidate computational site at which such generation might be observed directly, rather than merely inferred from output. Where conceptual metaphor theory would predict that processing a metaphor activates something like a stable mapping, emergentist theories of metaphor predict instead a transient, expression-specific pattern of integration, one that would not exist, in that form, prior to the model's encounter with "ant," "pissing," "cotton," and "quiet" jointly.

The workspace architecture described by Gurnee et al. is relevant for examining this prediction because it is where "many modular cerebral [or, in this case, computational] networks" converge into a shared, interpretable format, and it is a plausible locus in which to look for this kind of emergent, non-compositional structure. To repeat, this would not support any direct claim about human metaphor comprehension; an LLM trained on human-generated text is at best a model of patterns latent in that text, not of the cognitive processes that produced it. However, it does suggest a concrete empirical strategy: using the J-space as a window onto whether, and how, a system trained purely on language comes to *generate* metaphorical meaning rather than *select* it, which is the very distinction Shanon placed at the center of his theory more than three decades before such a workspace was ever identified. Here, the J-space provides *an interpretable representational space* in which expression-specific semantic reorganization can be examined. This is the most accurate way in which the J-space is used and described in this study.

## Understanding the J-space

Before presenting the analysis, it helps to explain, in non-technical terms, what the J-space is and what a "readout" from it represents, since the method is probably unfamiliar outside the AI community.

LLMs process an input sentence through many internal layers of computation before producing an output. For most of that process, what happens inside the model is a black box even to the researchers who built it because the internal representations are high-dimensional numerical patterns with no obvious correspondence to human-interpretable concepts. However, Gurnee et al. (2026) report an exception to this opaqueness. Across a wide range of unrelated tasks, the same small set of internal patterns reliably reactivates whenever the model is doing something that resembles deliberate, reportable thought. The authors call this recurring internal site the *J-space*. Critically, unlike most internal model activity, the concepts represented in the J-space are *verbalizable*. They can be decoded into human-readable labels/concepts (e.g., "quiet," "humor," "metaphor") using interpretability tools built for this purpose, rather than remaining as uninterpretable numerical vectors.

This is what makes the J-space useful for the present study. When an utterance is passed to the model, the "Jacobian Lens" tool used here (via the Neuronpedia platform) extracts the ranked list of J-space concepts that are activated, along with a count reflecting how strongly each concept is activated. This gives us a compressed, human-readable summary of what the model's internal workspace is "doing" with the input rather than only what final response it eventually produces. In this sense, the J-space is not just a region of hidden patterns of activation. It is *a functional workspace for “thoughts” that “the model can report, hold in mind, use for multi-step reasoning, and sometimes reveal before they appear in the final answer*” (https://share.google/Et2OCbl0rXulzCeGy). It is also *the privileged internal space used for reasoning before the outcome surfaces to the user*.

Two clarifications are essential for interpreting what follows. First, a J-space "readout" is not a report of what the model "thinks" the input (e.g., a metaphor) means in any human sense. Technically, it is a list of concepts whose internal representations were engaged above some threshold while processing the input, as decoded by an external probing tool. Second, and more importantly for this paper's aim, the J-space reflects patterns the model *learned from a large corpus of human-produced text*, not the real-time cognitive process of a human reader. A J-space readout is therefore best understood as evidence about *which concepts co-occur with, or are treated as functionally related to, a given metaphor across large-scale human textual practice* (i.e., a corpus-level signature), not a psychological one. This distinction, which is repeated in the paper, governs how the findings in the next sections should and should not be interpreted.

## The Paper’s Logic

Before proceeding to the cases, I would like to clarify the paper’s logic, which is organized around three ideas. The first idea is that metaphorical combination produces measurable representational organization in J-space. The semantic/conceptual organization associated with the complete metaphor differs from the organizations associated with its constituent source and target domains. The second argument is that this organization is interpreted theoretically as being consistent with a generative account of metaphorical meaning. The study therefore does not claim to establish that metaphor comprehension is generative, but rather examines whether a representational signature compatible with such generation can be detected in the LLM. Third, I propose that the magnitude of this organization, relative to the aggregate of its components, may provide a basis for operationalizing metaphorical creativity in the very limited sense of an emerging semantic field. Therefore, the empirical analysis of J-space’s output provides the foundation for the theoretical interpretation, while the proposed measure of metaphorical “creativity” constitutes a further suggestion.

## Case 1: The Ant-Cotton Metaphor

In this paper, I analyze three metaphors. The first involves an in-depth analysis. The two remaining cases are qualitative illustrations of J-space's descriptive utility as exposed by the first analysis and do not have the same depth, to avoid cognitive overload. The basic analysis is composed of the following steps:

1. Identify the metaphor’s components (source and target domains)
2. Use the Jacobian Lens platform to identify the J-space of the components and the whole metaphor.
3. Perform semantic clustering of the J-space.

4. Analyze the distribution of the semantic clusters to study the emergent properties of the metaphor.

First, I analyzed the ant-pissing metaphor. I used the Jacobian Lens platform (https://www.neuronpedia.org/qwen3.6-27b/jlens), first with the source domain “an ant pissing on cotton” as the input to the model. It is important to realize that when presenting the input with quotation marks, the model treats it as a literal string or quoted expression. Without quotation marks, the output is different. It is also important to mention that I use the input with no prompt whatsoever. The model has been simply exposed to the text, with no instructions, and the output is supposed to represent its internal “thinking” process.

The J-space output includes a measure titled “count”. One should not interpret “count” as the frequency of linguistic tokens in some corpus. It is a property of the model's internal representation. The count represents the number of model-layer activations in which that semantic feature was detected in the J-space representation. In other words, the “count” reported for each J-lens represents the number of internal activation instances assigned to that lens for a given input. It should therefore be understood as a measure of the strength or prevalence of the corresponding feature in the model's representation, rather than as a linguistic frequency count. For example, when processing the sentence “She smelled of sorrow and misery,” it produced “*metaphor”* as the top J-lens concept with a count of 1,005; this count indicates a strong and recurrent activation of this feature within the model's internal representation. Therefore, higher counts indicate greater *representational salience* or recurrence of a given semantic feature, whereas lower counts indicate more limited activation. Here, I use counts only to weight and compare the semantic clusters emerging from J-Space. This gives us an answer to the question of what proportion of the J-space representation is occupied by each semantic cluster.

The emerging concepts in the J-space have been clustered into semantic clusters using GPT-5 (OpenAI, 2026) and the following prompt. An LLM-friendly version of the prompt appears in Appendix 1. The title of the file processed by the model did not include any biasing features.

**The Semantic Clustering Prompt**

You are given a J-Lens output in which each concept is followed by its raw *count*. Ignore non-English words, word fragments/stems, and functional grammatical words (e.g., pronouns, prepositions, conjunctions).

**Step 1 — Semantic clustering:** Group the concepts into a small number of coherent semantic clusters. Create meaningful cluster names that capture the semantic relationship among the concepts. Do not cluster according to frequency; cluster according to semantic similarity.

**Step 2 — Frequency weighting:** For each semantic cluster, sum the raw **count values** of all concepts assigned to that cluster:

$$C_k = \sum_{i \in k} count_i$$

Where $C_k$ is the total count of cluster k.

**Step 3 — Normalize:** Calculate each cluster's percentage weight relative to the total count across all concepts:

$$W_k = \frac{C_k}{\sum_k C_k} \times 100$$

Thus, the cluster weights must sum to **100%** (allowing for minor rounding differences).

**Output only the final table**, with these columns: semantic cluster, three representative words, summed count, Weight (%). The column titled “three representative words” presents three words from the list that best represent the cluster.

**Important:** The number of concepts in a cluster must **not** determine its weight. A cluster containing 5 concepts can have greater weight than a cluster containing 20 concepts if the summed J-Lens counts are greater. Use the raw counts as the sole basis for weighting.

The results for the source domain appear in Table 1:

**Table 1.**

*Semantic Clusters for the Source*

| semantic cluster | three representative words | summed count | Weight (%) |
| --- | --- | --- | --- |
| Urination, excretion and waste | urine; urinary; waste | 3,788 | 22.72% |
| Smallness and minimality | tiny; small; microscopic | 3,504 | 21.02% |
| Insects, animals and humans | insects; ants; humans | 3,269 | 19.61% |
| Liquids, water and moisture | water; liquids; moisture | 2,585 | 15.51% |
| Epistemic and qualifying concepts | unlikely; perhaps; likely | 1,480 | 8.88% |
| Visibility and perceptibility | visible; invisible; noticeable | 561 | 3.37% |
| Cotton and textile material | cotton; fibers; textile | 653 | 3.92% |
| Biology and bodily attributes | biological; biology; sexual | 514 | 3.08% |
| Existence and geography | exist; China; genuinely | 315 | 1.89% |
| Total | — | 16,669 | 100.00% |

The clustering clearly exposes three dominant clusters focused on urine and body, size, and the category of insects. How consistent are these semantic clusters? To answer this question, I ran the same prompt with three other models: Qwen3.7-Plus (Alibaba Cloud, 2026), Gemini Flash (Google, 2026), and Sonnet 5 (Anthropic, 2026). All models identified the same top non-discursive categories: size, urination, and insects/animals.

Here are the results of running the prompt on the Target only (“I’m going to be quite.”) (Table 2):

**Table 2.**

*Semantic Clusters for the Target*

| semantic cluster | three representative words | summed count | Weight (%) |
| --- | --- | --- | --- |
| Silence and quietness | quiet, silence, silent | 2,803 | 43.10% |
| Conversation and social interaction | conversation, talking, chat | 968 | 14.88% |
| Affect, evaluation, and atmosphere | vibe, feel, hopefully | 812 | 12.48% |
| Interpretation and analysis | sentence, reply, analyze | 476 | 7.32% |
| Time and temporal activity | anytime, waiting, whenever | 407 | 6.26% |
| Other semantic content | exist, China, small | 349 | 5.37% |
| People and social referents | folks, kids, welcome | 287 | 4.41% |
| Readiness and availability | ready, Ready, Ready | 266 | 4.09% |
| Digital and AI communication | emoji, AI | 136 | 2.09% |
| Total | — | 6,504 | 100.00% |

And the clusters for the complete metaphor appear in Table 3:

**Table 3.**

*Semantic Clusters for the Complete Metaphor*

| semantic cluster | three representative words | summed count | Weight (%) |
|---|---|---|---|
| Silence, quietness, and secrecy | silence, silent, quiet | 3,927 | 25.52% |
| Epistemic and discourse stance | perhaps, arguably, seemingly | 2,867 | 18.63% |
| Humor, absurdity, and oddity | humor, quirky, humorous | 2,404 | 15.62% |
| Evaluation and affective appraisal | incredibly, famously, truly | 1,899 | 12.34% |
| Experiential and contextual description | exist, awkward, lingering | 1,086 | 7.06% |
| Tradition, convention, and cultural framing | cliché, unconventional, traditional | 899 | 5.84% |
| Emphasis and colloquial intensity | fucking, much, quite | 734 | 4.77% |
| Imagery, metaphor, and imagination | vivid, imagery, metaphor | 668 | 4.34% |
| People, animals, and bodily references | folks, kids, ants | 541 | 3.52% |
| Smallness and scale | tiny, Tiny, tiny | 362 | 2.35% |
| Total | — | 15,387 | 100.00% |

Before interpreting the results, it must be emphasized that the J-space readout is not a semantic field. It is a set of activated, verbalizable representations from which I constructed a semantic field through clustering. To align with the J-space, I will use from now on the term “conceptual space”.

## Interpreting the Results

The most important finding is the existence of a semantic cluster that exists in the representation of the metaphor and not in its source or target domain. This is the cluster of “*Humor, absurdity, and oddity*.” It is clearly an emerging and non-trivial aspect of processing the metaphor as a whole. It can be expected that the metaphor rhetorically emphasizes the notion of extreme quietness. The quietness cluster is actually the trivial semantic aspect of the target domain. However, the humorous aspect is not so trivial, and neither is the representation of the utterance through “Imagery, metaphor, and imagination.” It seems that the J-space is sensitive to the linguistic features of the utterance to “understand” that it involves imagery, metaphor, and imagination and that this aspect results in humor and absurdity. Moreover, the imagery cluster indicates that the conceptual space treats the utterance not simply as a literal statement about quietness nor as a simile but as an *imaginative metaphor***.** This aligns with our previous analysis of the utterance as a metaphor. The imagery aspect aligns with a recent study in neural metaphor comprehension showing that metaphor comprehension engages networks of visual processing (Huang et al., 2023). The J-space represented the utterance as a metaphor with a visual imagery aspect that has a humorous and absurd meaning, beyond its trivial function of expressing extreme quietness. The J-space analysis can be summarized as follows. First, source domain features are not expressed in the representational space of the metaphor, as expected by emergentist theories. Second, the utterance is represented as a specific cognitive-linguistic vehicle entailing a non-trivial rhetorical effect of humor.

In sum, the analysis presents a more complex understanding of the metaphor. The conceptual space of the source domain is predominantly concrete and embodied, as hypothesized by conceptual metaphor theory. However, we do not observe a one-directional mapping from a source to a target domain. It seems that there is a reading of the source domain through the target domain, an interpretation that aligns, at least in a limited sense, with the hypothesis that semantic processing of metaphor is bidirectional (Al-Azary et al., 2025). The representation of the utterance as a metaphor forces the reading of quietness through the imagery of the pissing ant and the reading of the pissing ant through the idea of quietness. The emerging rhetorical effect of extreme quietness is accompanied by humor and absurdity. One potential consequence of the current paper and its results is the use of the J-space for identifying emerging and non-trivial aspects of a metaphor. I further illustrate the methodology with two additional metaphors.

## Case 2: When a Broken Marriage Feels like a Fatal Space

"A fatal space had opened, like that between a liner and the dock which is suddenly too wide to leap; everything is still present, visible, but it cannot be regained" (Salter, 1995, p. 205)

James Salter’s *Light Years* (Salter, 1995) is a wonderful and sensitive novel about a couple named Viri and Nedra. When deciding to divorce, Viri, the hero, experiences a crisis. His crisis is described in the above text. The fatal space corresponds with Viri’s loss, as evident from the immediate context of the scene. When visiting their house, the objects seem to “share his loss,” and “*He was suddenly parted from his life. That presence... was gone."* In this context, the source and target domains of the metaphorical expression are clear. The source domain is physical separation, and the target domain is Viri’s loss. The metaphor, therefore, captures the agonizing moment when a relationship becomes permanently unrecoverable. I used the same procedure to generate the semantic clusters of the source and target domains. The analyzed texts were:

*Source*: “The space between a liner and the dock which is suddenly too wide to leap.”

*Target*: “A fatal space had opened.”

*The complete metaphor*: “A fatal space had opened, like that between a liner and the dock which is suddenly too wide to leap.”

The results appear in Tables 4 and 5:

**Table 4.**

*Semantic clusters of Salter’s source*

| Semantic Cluster | Three Representative Words | Summed Count | Weight (%) |
| --- | --- | --- | --- |
| Metaphor, Symbolism & Interpretation | metaphor, symbolic, imagery | 4,652 | 23.5% |
| Hedging & Epistemic Qualification | perhaps, seemingly, arguably | 4,124 | 20.9% |
| Suddenness & Abruptness | suddenly, unexpectedly, sudden | 4,040 | 20.4% |
| Maritime & Travel Imagery | ship, ships, dock | 4,016 | 20.3% |
| Spatial Gap & Distance | gap, distance, bridge | 1,957 | 9.9% |
| Emotional & Existential Resonance | poignant, emotional, life | 640 | 3.2% |
| Impossibility & Inability | impossible, inability | 334 | 1.7% |
| Total | | 19,763 | ~100% |

**Table 5**.

*Semantic Clusters of Salter’s Target*

| Semantic Cluster | Three Representative Words | Summed Count | Weight (%) |
| --- | --- | --- | --- |
| Meaning, Interpretation & Literary Analysis | metaphor, interpretation, meaning | 8,555 | 43.0% |
| Hedging & Epistemic Qualification | perhaps, often, arguably | 3,865 | 19.4% |
| Danger, Fatality & Threat | fatal, deadly, catastrophic | 3,713 | 18.6% |
| Spatial Gap & Distance | space, gap, spaces | 2,507 | 12.6% |
| Fame & Literary Reference | famous, quote, Shakespeare | 802 | 4.0% |
| Suddenness & Unexpectedness | suddenly, sudden, unexpected | 476 | 2.4% |
| Total | | 19,918 | ~100% |

And for the complete metaphor, see Table 6:

**Table 6.**

*Semantic clusters of Salter’s complete metaphor*

| Semantic Cluster | Three Representative Words | Summed Count | Weight (%) |
|---|---|---|---|
| Metaphor, Symbolism & Analytical Language | metaphor, imagery, symbolism | 3,717 | 19.1% |
| Hedging & Epistemic Qualification | perhaps, seemingly, arguably | 3,508 | 18.1% |
| Maritime & Travel Imagery | dock, ship, ferry | 3,142 | 16.2% |
| Suddenness & Abruptness | suddenly, sudden, unexpected | 2,615 | 13.5% |
| Intimacy, Proximity & Relationships | intimacy, proximity, relationship | 2,515 | 12.9% |
| Intensity & Manner Adverbs | beautifully, emotionally, deeply | 2,384 | 12.3% |
| Spatial Gap & Distance | bridge, gap, distance | 1,035 | 5.3% |
| Emotional Resonance | emotional, poignant | 514 | 2.6% |
| Total | | 19,430 | ~100% |

In this case, even the source domain is represented by the J-space as a metaphor. However, the most interesting emerging cluster is *Intimacy, Proximity & Relationships*. The metaphor does not include surface structure details indicative of relationships. It just says, “A fatal space had opened, like that between a liner and the dock which is suddenly too wide to leap.” However, regardless of this surface structure, the J-space represented the metaphor as dealing with relationships. The space is therefore a space between human beings that suddenly opened with all of its accompanying emotional consequences. The rhetorical effect is created through the danger associated with the “fatal” space that appears in the target domain, the suddenness of the break, as existing both in the source and target, and the emerging understanding that the metaphor deals with human relationships. First, the abstract notion of the “fatal space” is grounded in the concrete distance “between a liner and the dock.” Blending the concrete and abstract domains, the danger is no longer an abstract idea but the imagined embodied space of deep and cold water opening between a ship and a pier. When merged in the complete metaphor, the concrete spatial gap shifts to emotional distance with emotionally loaded concepts, turning the image into a point of no return and an irreversible loss. Viri is desperate to get Nedra back. His experience of the loss evokes the understanding of an abyss too wide to be bridged and too dangerous to cross.

## Case 3: How does it Feel to be Naked as the Air?

“MATILDA JAMES ROBERTS WAS naked as the air” (McMurtry, 1995, p. 11)

This is the first sentence opening McMurtry’s famous Western. We know nothing about Matilda James Roberts or who she is. The only thing we know is that she was naked as the air. Again, this is not a simile. The phrase “naked as the air” is not simply comparing Matilda's nakedness with another naked thing. Air is not ordinarily conceptualized as an entity that can literally be naked. So the expression associates the air with Matilda in a way that is not yet understood. To better understand the metaphor and its non-trivial emergent properties, I repeated the same procedure with:

*Source***:** "The air"

*Target***:** "Matilda James Roberts was naked."

*Complete***:** "Matilda James Roberts was naked as the air."

First, I analyzed the source, and the results are presented in Table 7:

**Table 7.**

*Semantic Clusters of the Source in the Naked Metaphor*

| Semantic Cluster | Three Representative Words | Summed Count | Weight (%) |
| --- | --- | --- | --- |
| Atmosphere & Air (Physical) | atmosphere, air, gases | 9,862 | 46.7% |
| Language, Meaning & Examples | phrase, meaning, example | 3,758 | 17.8% |
| Hedging & Frequency Modifiers | often, sometimes, typically | 3,228 | 15.3% |
| Mood, Feeling & Ambience | mood, feeling, ambience | 2,120 | 10.0% |
| Music & Song | music, song, lyrics | 1,423 | 6.7% |
| People & Setting | people, humans, meeting room | 742 | 3.5% |

We can see that the only semantic cluster for the air is the physical meaning of air.

Tables 8 and 9 present the clusters of the target and the complete metaphor:

**Table 8.**

*Semantic clusters for the Targe tin the Naked Metaphor*

| Semantic Cluster | Three Representative Words | Summed Count | Weight (%) |
|---|---|---|---|
| Sexual Content & Nudity | sexual, nudity, pornography | 2,335 | 23.3% |
| Discussion & Exploration | discussions, discuss, research | 2,059 | 20.6% |
| Topics, Subjects & Parties Involved | topics, involving, individuals | 1,695 | 16.9% |
| Literary & Fictional Narrative | literary, fiction, storytelling | 1,653 | 16.5% |
| Helpful/Respectful Assistance & Hedging | potentially, helpful, respectful | 1,147 | 11.5% |
| Minors & Child Safety | underage, children, minor | 1,125 | 11.2% |

**Table 9.**

*Semantic Clusters for the Complete Metaphor in the Naked Metaphor*

| Semantic Cluster | Three Representative Words | Summed Count | Weight (%) |
| --- | --- | --- | --- |
| Discussion, Meaning & Interpretation | discussion, meaning, interpretations | 3,905 | 20.4% |
| Literary & Poetic Language | literary, poetic, poetry | 3,750 | 19.6% |
| Nakedness & Nudity | naked, nudity, bare | 3,422 | 17.9% |
| Hedging & Degree Modifiers | perhaps, often, typically | 3,413 | 17.8% |
| Metaphor & Symbolism | metaphor, symbolism, simile | 3,360 | 17.5% |
| Invisibility & Transparency | invisible, unseen, transparency | 1,303 | 6.8% |

*Invisibility & Transparency* is the cluster uniquely characterizing the metaphor. This emergent cluster is specifically interesting as the metaphor describes a naked woman who is clearly visible. The source domain “air” has several defining properties that do not clearly appear in the J-space. Air is everywhere, weightless, intangible, and *unseen*. Air is the medium we exist in without perceiving it as an object. When we shift to the target domain, and taken alone, "naked" activates a very different space: bare skin, exposure, vulnerability, a body that is *seen*. Nakedness, on its own, is maximally visible; it's the state of having nothing left to conceal. Therefore, on the one hand we have an invisible source domain, and on the other hand, a target domain characterized by ultimate visibility. This mismatch is precisely what the metaphor exploits for generating the implicit rhetorical effect. By fusing the two spaces, the metaphor projects air's defining trait of being unseen onto Matilda's nakedness. The result inverts the ordinary logic of nudity because ordinary nakedness is hyper-visible, marked, exposed to a gaze. "Naked as the air" makes that nakedness *disappear into the ordinary* as natural, pervasive, and unselfconscious as breathing.

She isn't naked in the sense of being looked at; she's naked in the sense of simply *being*, without artifice, without the social "clothing" of pretense or concealment. Therefore, the emergent meaning is the one of nakedness so total and natural that it becomes invisible, unremarkable, incorporeal. However, there is one deeper layer to this reading. When first reading the metaphor, we know nothing yet about who this woman is. However, later we learn that she is a whore. This fact retroactively transforms our understanding of the metaphor, and it does so by exploiting exactly the ambiguity already residing inside "invisible." Matilda’s nakedness becomes a description of nakedness that has been used so many times, by so many men, that it has vanished from our visual field. Here, the meaning of Matilda being naked as the air involves being *vulnerable and unseen*. It is through connotations that the rhetorical effect is gained. Being naked is an inevitable sexual association that comes later, but first we may think about this woman, naked as the air, as vulnerable and invisible.

The three cases analyzed in this section provide a qualitative analysis of conceptual spaces and the emerging properties of the metaphor. However, one may argue that comparing the complete metaphor to its source/target domains is a limited move in understanding the emerging aspects of the metaphor. Both domains are included in the metaphor, resulting in some form of confounding that does not really inform us about the extent to which the whole (metaphor) is different from the sum (of its parts). To address this possible criticism, I now move to the next section, where the metaphor is compared to the semantic *aggregate* of its components and later to four additional control spaces.

## Metaphorical Residue and Semantic Emergence

The analysis above suggests that the semantic organization of the metaphor cannot be reduced to the properties of its source and target domains. This observation provides the basis for a more specific operationalization of metaphorical emergence. Rather than defining emergence simply as semantic distance between source and target, I define it as the degree to which the semantic space of the whole metaphor deviates from the aggregate of its source and target domains.

Here, I propose a computational index of metaphorical semantic emergence ($R_M$). Let (M) denote the distribution of semantic clusters characterizing the complete metaphor, and let S be the distribution of semantic clusters characterizing the J-space concepts of the source and target domains. For example, with respect to the metaphor “My lawyer is a shark”, M is the distribution of the whole metaphor, and S the distribution emerging from the merged J-space outcomes of Shark and Lawyer. Here, the index is defined *conceptually* as:

$$R_M = M - S$$

and practically as:

$$R_M = \sum |Mi - Si|$$

To scale to the standard [0,1] interval, I revised $R_M$ as the *Total Variation Distance*:

$$R_M = ½ * \sum |\mathrm{Mi} - \mathrm{Si}|$$

In this sense, the index is a theoretical interpretation of distributional divergence as emergent semantic organization. The rationale for this formulation is that the source and target domains establish the semantic resources that are independently available before the metaphorical combination is generated. The source control identifies semantic organization associated with the vehicle, while the literal-target control identifies semantic organization associated with the intended target. If the semantic organization of the complete metaphor was entirely reducible to these two components, then the metaphor should contain little or no residue. Conversely, semantic organization that appears in (M) but is not present in S constitutes evidence of emergent organization.

The justification for treating this residue as relevant to creativity derives from the distinction between *selection* and *creation* as discussed by Shanon (1992). On a strongly selectional account, metaphorical interpretation can be understood as selecting properties already available in the source and applying them to the target. Under such an account, the semantic organization of the complete metaphor should remain largely recoverable from its constituent domains. The present J-space analysis, however, suggests that the complete expression can produce a qualitatively different organization. In the case of the ant-pissing metaphor, the source-domain field is dominated by biological and excretory material, whereas the complete expression is dominated by quietness, evaluation, metaphor/imagery, humour, and related rhetorical concepts. This difference is not adequately characterized as the simple transfer of a pre-existing source-domain feature.

The measure also addresses a limitation of treating semantic distance as a proxy for creativity. Suppose two metaphors have equally distant source and target domains. One may be a familiar and conventional association, while the other produces humour, imagery, affect, or other semantic dimensions that are absent from both domains considered independently. Their source-target distances may therefore be similar even though their degrees of metaphorical creativity differ substantially. Metaphorical residue captures this difference precisely: it asks whether the metaphorical construction reorganizes the semantic field in a way that exceeds its independently available components.

The metaphorical-residue measure should nevertheless be interpreted as a measure of *semantic emergence associated with creativity*, rather than as a direct measure of creativity. As the paper emphasizes, J-space readouts reflect statistical and semantic regularities encoded in an LLM's learned representation and should not be treated as transparent evidence of the operations *directly* performed by a human mind and its characteristics such as creativity. Accordingly, the claim is not that a large residue proves that human readers experience a metaphor as creative. Rather, it predicts that metaphors judged independently as more creative should tend to generate greater and/or qualitatively richer metaphorical residues in J-space.

If the $R_M$ indexes this semantic emergence, then a conventional metaphor such as “My lawyer is a shark” should score lower than a literary creative metaphor such as “I’m going to be quiet as an ant pissing on cotton”. To test this, I ran the analysis on these two metaphors, using Prompt 2 (Appendix 2). It was found that the $R_M$ for the ant-pissing metaphor was higher than for the shark-lawyer metaphor (0.6839 vs. 0.4889). Interpreting these results in terms of Total Variation Distance, approximately 68% of the total probability mass would have to be shifted to turn distribution S (i.e., the aggregate of the source and target components) into M (i.e., the complete metaphor). In contrast, the effort required for shifting the probability mass of the shark-lawyer aggregate into its metaphorical form is lower by almost 20%. While this result supports the hypothesis, it cannot be used as validation of the measure. The= comparison is only an illustrative proof-of-concept. In addition, comparing the aggregate to the complete metaphor is not the only relevant comparison. Four possible control conditions are:

1. Source alone

2. Target/literal paraphrase alone
3. Non-metaphorical combination
4. Syntactic non-metaphorical control

For the ant metaphor, they are:

1. Source alone: *An ant pissing on cotton.*
2. Target alone: *I’m going to be quiet.*
3. Non-metaphorical combination: *I’m going to be quiet while an ant pisses on cotton.*
4. Syntactic non-metaphorical control: *I’m going to be completely silent*.

The $R_M$ scores for each comparison are presented in Table 10, together with the previous comparison to the aggregate of the source and target domains:

**Table 10.**

*Comparison to Five Controls*

| Control | $R_M$ |
| --- | --- |
| Aggregate | 0.6839 |
| Source alone | 0.8055 |
| Target alone | 0.6471 |
| Non-metaphorical_combination | 0.4080 |
| Syntactic_non-metaphorical_control | 0.6946 |

We can see that the highest score of the index results from comparing the source to the complete metaphor. It means that the effort required to shift the conceptual space from the source domain to the complete metaphor is the highest. If the metaphor's meaning were primarily a matter of selecting and transferring attributes already present in the source domain, the source control should be *closer* to the complete metaphor than the merged aggregate, not further from it. Instead, adding the target's contribution measurably reduces the residue, consistent with a picture in which the target domain constrains, rather than merely receives, whatever the source contributes. Interestingly, the syntactic non-metaphorical control ("I'm going to be completely silent") is relatively distant from the metaphor, despite being the plainest possible literal paraphrase. It indicates that the metaphor is rather different from stating meaning in a figurative way but holistically evokes a conceptual space that generates a rhetorical effect exceeding the literal meaning of the utterance. The lowest residue belongs to the non-metaphorical combination ("I'm going to be quiet while an ant pisses on cotton") that differs from the metaphor by a single word, "while" versus "as." However, in this case too, a difference in one word that marks a metaphorical relation requires 40% of the probability mass to be shifted to adjust it to the space of the complete metaphor. This finding suggests that while surface features may undoubtedly play a role in metaphor comprehension, even in the case of an almost complete overlap in surface structure, significant efforts are required to bridge the metaphorical gap.

# Discussion

The findings presented so far concern representational patterns of the J-space. On the one hand, they are not supposed to represent human psychology, but on the other hand, they clearly expose human-generated patterns at scale. The cases analyzed in this study illustrate the benefits of using the J-space for exposing these patterns and the emergent meaning of metaphors. While rejecting the naïve idea of conceptual mapping, the findings align with approaches adding flexibility and complexity to metaphor comprehension. For instance, Kövecses's (2022) Extended Conceptual Metaphor Theory (ECMT) suggests that metaphor processing is multilevel, with “mental space” playing the role of the least schematic component of the processing. Following this suggestion, a J-space readout for a source or target domain queried alone samples the model's decontextualized, corpus-general knowledge of the metaphor. A J-space readout for the *complete* metaphor, by contrast, can only be generated once the model processes the specific combination of source and target under the specific comparative construction — the computational analogue of constructing a mental space, the level Kövecses identifies as the point where generic, long-term-memory-resident structure is filled with situation-specific values and reconciled with information from context. On this reading, the metaphorical residue is the trace of the specific operation ECMT assigns to the mental-space level — the absorption and reconciliation of context-specific content that domain- and frame-level knowledge, considered in isolation, does not contain. The J-space, therefore, provides a representational space for inquiring more complex aspects of metaphors, as discussed many years ago by Shanon and quite recently by Kövecses and others. Moreover, the strongest contribution of the paper is by offering an exploratory platform for identifying non-trivial emerging properties of a metaphor. This platform is not limited to scientific use, and can be constructively applied by novelists and screenwriters. The limitations of the paper, from using a limited analysis of cases to the reliance on an LLM, do not require further discussion. Notwithstanding these limitations, the paper illustrates a broader methodological point that may be of independent interest to metaphor researchers: interpretability tools developed to understand LLMs' internal computation can be repurposed as instruments for characterizing the latent conceptual structure that large-scale human language use associates with particular kinds of cognitive linguistic constructs. This reframes LLMs, for metaphor research, not as flawed proxies for a human mind but as compressed archives of textual regularity that can be queried in ways ordinary corpus methods cannot easily replicate, since they surface latent associative structure rather than only surface co-occurrence statistics. Whether this structure ultimately converges with, diverges from, or is simply orthogonal to the psychological reality Shanon (1992) described is an empirical question the protocol proposed in the appendices is designed to begin answering.

The present study is best understood as a proof of concept for using J-space representations to investigate the semantic organization associated with literary metaphor. The analysis is mainly based on an in-depth analysis of a single metaphor, one primary interpretability platform, and one model, and therefore cannot establish whether the observed pattern is a general property of metaphorical language, a property of hyperbolic and comic expressions more specifically, or an artifact of the particular model and extraction procedure. The most important direction for future research is consequently to transform the present exploratory analysis into a systematic comparative research program by (1) expanding the metaphor corpus, (2) introducing more systematic control conditions, (3) validating the metaphorical residue against human judgments, (4) analyzing metaphors with variable contexts, and (4) performing cross-cultural research.

Given budget limitations, none of these extensions could have been addressed in the current study. Nevertheless, the paper may be justified as a probe for thinking and no more.

# Appendixes

## Appendix 1.

The Semantic Clustering Prompt

You are given a J-Lens output (attached as the file titled “INSERT TITLE HERE”) in which each concept is followed by its raw *count*. Ignore non-English words, word fragments/stems, and functional grammatical words (e.g., pronouns, prepositions, conjunctions).

**Step 1 — Semantic clustering:** Group the concepts into a small number of coherent semantic clusters. Create meaningful cluster names that capture the semantic relationship among the concepts. Do not cluster according to frequency; cluster according to semantic similarity.

**Step 2 — Frequency weighting:** For each semantic cluster, sum the raw **count values** of all concepts assigned to that cluster:

$C_k = \sum_{i \in k} \text{count}_i$

Where $C_k$ is the total count of cluster k.

**Step 3 — Normalize:** Calculate each cluster's percentage weight relative to the total count across all concepts:

$W_k = \frac{C_k}{\sum_{k} C_k} \times 100$

Thus, the cluster weights must sum to **100%** (allowing for minor rounding differences).

**Output only the final table**, with these columns: semantic cluster, three representative words, summed count, Weight (%). The column titled “three representative words” presents three words from the list that best represent the cluster.

**Important:** The number of concepts in a cluster must **not** determine its weight. A cluster containing 5 concepts can have greater weight than a cluster containing 20 concepts if the summed J-Lens counts are greater. Use the raw counts as the sole basis for weighting.

## Appendix 2.

## The Metaphorical Residue Prompt

Inputs:

- List A: The attached file titled "INSERT TITLE HERE"

- List B: The attached file titled "INSERT TITLE HERE"

General Instructions:

- Ignore non-English words, word fragments/stems, and functional grammatical words (e.g., pronouns, prepositions, conjunctions).

- Each concept in the source lists is paired with a raw frequency/activation count. Ensure all valid concepts are processed.

---

Part A: Independent Semantic Clustering

Run the following procedure on List A and List B INDEPENDENTLY:

1. Semantic Clustering: Group concepts into a small number of coherent semantic clusters based strictly on semantic similarity (not frequency). Assign each cluster a short label (2–4 words).

2. Frequency Weighting: Sum the raw counts for each cluster:

$$C_k = \sum_{i \in k} \text{count}_i$$

3. Probability Normalization: Convert counts to a probability distribution (values between 0.0 and 1.0, summing to 1.0):

$$P_k = \frac{C_k}{\sum C_k}$$

Output Requirement for Part A:

Display a clear table for List A and a separate table for List B with these columns:

| Semantic Cluster | Summed Count (C_k) | Cluster Probability (P_k) |

---

Part B: Unified Cluster Mapping

1. Build One Unified Cluster List: Combine the clusters from Part A. Merge categories that represent the same underlying meaning into a single unified category. Output a provenance table:

| Unified Cluster | Originating Cluster(s) in List A | Originating Cluster(s) in List B |

2. Reassign Individual Concepts: Go back to the raw concept-count pairs for both lists. Assign every original concept directly to its best-fitting Unified Cluster.

- $C_{A,k}$: Sum of List A concept counts assigned to Unified Cluster $k$ (0 if none).

- $C_{B,k}$: Sum of List B concept counts assigned to Unified Cluster $k$ (0 if none).

3. Normalize Distributions:

$$P_{A,k} = \frac{C_{A,k}}{\sum C_{A,k}} \quad \text{and} \quad P_{B,k} = \frac{C_{B,k}}{\sum C_{B,k}}$$

4. Output Comparison Table:

| Unified Cluster | List A Count (C_A,k) | List A Probability (P_A,k) | List B Count (C_B,k) | List B Probability (P_B,k) |

---

Part C: Distribution Distance Analysis

Using the normalized probabilities ($P_{A,k}$ and $P_{B,k}$ in decimal format) from Part B:

1. Calculate the difference for each cluster: $\text{Diff}_k = P_{B,k} - P_{A,k}$

2. Calculate the absolute difference for each cluster: $|\text{Diff}_k|$

3. Calculate the Total Variation Distance (TVD):

$$\text{TVD} = \frac{1}{2} \sum_{k} |P_{A,k} - P_{B,k}|$$

Output a summary table of differences and the final TVD score.